\pdfoutput=1
\documentclass{article}

\PassOptionsToPackage{numbers, compress}{natbib}

\usepackage[main, final]{neurips_2026}

\usepackage[utf8]{inputenc}
\usepackage[T1]{fontenc}
\usepackage{hyperref}
\usepackage{url}
\usepackage{booktabs}
\usepackage{amsfonts}
\usepackage{nicefrac}
\usepackage{microtype}
\usepackage{siunitx}
\usepackage[table]{xcolor}
\usepackage{multirow}
\usepackage{multicol}
\usepackage{amsmath}
\usepackage{amssymb}
\usepackage{cleveref}
\usepackage{graphicx}
\usepackage{pifont}
\usepackage{wrapfig}
\usepackage{subcaption}
\usepackage{caption}
\usepackage{enumitem}
\usepackage{array}
\usepackage{tabularx}
\usepackage{colortbl}

\definecolor{yellow}{rgb}{1, 1, 0.7}
\definecolor{orange}{rgb}{1, 0.85, 0.7}
\definecolor{red}{rgb}{1, 0.7, 0.7}
\newcolumntype{Y}{>{\centering\arraybackslash}X}

\title{GAMMA: A Feed-Forward 4D Gaussian Reconstruction Model for Novel View Synthesis of Monocular Videos}

\author{%
  \textbf{Weiqi Zhang}$^{1*}$\quad \textbf{Junsheng Zhou}$^{1*}$\quad \textbf{Xuancheng Zhang}$^{1,2}$ \\
  \textbf{Juntong Fang}$^{1}$\quad \textbf{Zequn Chen}$^{2}$\quad \textbf{Donglin Di}$^{2}$\quad \textbf{Yu-Shen Liu}$^{1\dagger}$ \\[0.1cm]
  {\normalfont\small $^{1}$School of Software, Tsinghua University, Beijing, China\quad $^{2}$Li Auto} \\
  {\ttfamily\small \{zwq23, zhou-js24, fangjt21\}@mails.tsinghua.edu.cn} \\
  {\ttfamily\small \{zhangxuancheng,chenzequn,didonglin\}@lixiang.com\quad liuyushen@tsinghua.edu.cn}
}

\begin{document}

\maketitle

\begingroup
\renewcommand{\thefootnote}{}
\footnotetext{$^{*}$Equal contribution. $^{\dagger}$Corresponding author.}
\endgroup

{
    \centering
    \captionsetup{type=figure}
    \includegraphics[width=0.82\textwidth]{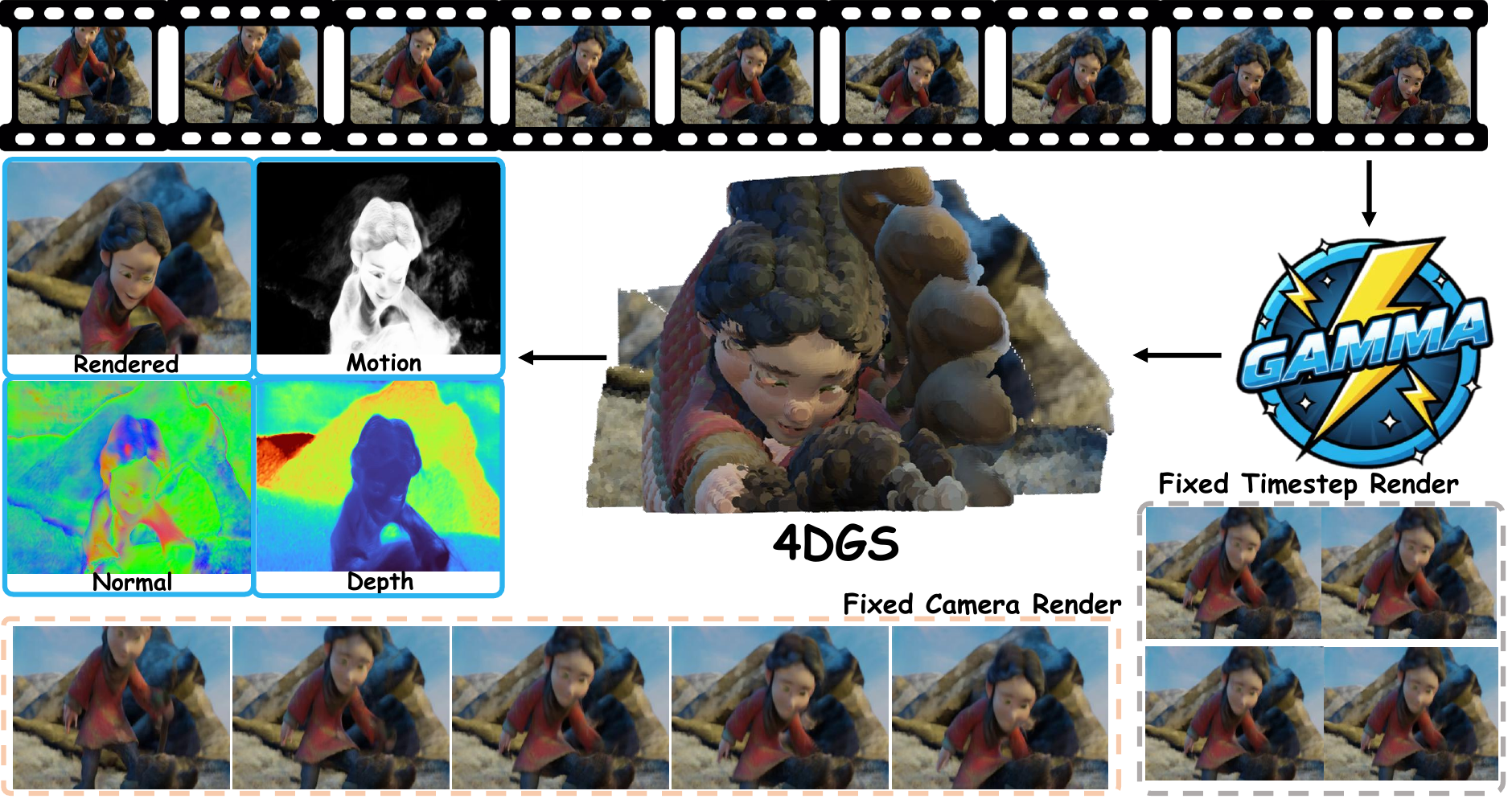}
    \captionof{figure}{GAMMA reconstructs 4D Gaussian Splatting from monocular videos, enabling real-time novel view synthesis across different timesteps.}
    \label{fig:teaser}
}

\begin{abstract}
We present \textbf{GAMMA}, a feed-forward model that reconstructs 4D Gaussian Splatting from monocular videos, enabling dynamic novel view synthesis in real-time. Most existing approaches for dynamic scene modeling require multi-view videos as input or costly per-scene optimization. In contrast, GAMMA learns a unified 4D scene representation from monocular videos and directly predicts 4D Gaussian primitives within seconds. The key insight of GAMMA lies in its unified Gaussian reconstruction model, which jointly estimates temporally consistent geometry, appearance, and motion from the input video. We train GAMMA on a mixture of synthetic and real-world videos, and it reconstructs an input clip in a single forward pass without per-scene optimization. The reconstructed GAMMA representation supports interactive scene exploration via real-time rendering across timesteps and local viewpoints. Extensive experiments demonstrate that GAMMA outperforms existing methods in both reconstruction fidelity and efficiency. \textit{Project Page: \url{https://weiqi-zhang.github.io/GAMMA}}.

\end{abstract}

\section{Introduction}
\label{sec:intro}
This paper aims to address the challenging task of reconstructing 4D scenes from monocular videos, enabling real-time dynamic novel view synthesis across timesteps and local viewpoints. This task is fundamental to various computer vision and graphics applications, including VR/AR, film production, and robotics. Most existing approaches~\cite{yang2023gs4d,wang2025freetimegs,Wu_2024_CVPR,yang2023deformable3dgs} rely on optimization-based frameworks that fit monocular videos to 4D Gaussian Splatting (4DGS) representations using carefully designed priors from pretrained models and geometric constraints. However, these methods typically require hours of per-scene optimization to capture dynamic geometry and appearance.

Recently, feed-forward reconstruction models~\cite{streamVGGT,wang2025continuous,wang2025pi3,keetha2025mapanything,ma20254dlrm,liang2024btimer,fang2026more} have shown great promise for achieving efficient and high-quality 3D reconstruction. Starting from DUSt3R~\cite{dust3r_cvpr24} and extended by follow-up works such as MASt3R~\cite{mast3r_eccv24} and VGGT~\cite{wang2025vggt}, these methods predict dense pointmaps from image pairs, enabling 3D reconstruction within seconds. Extending this paradigm to dynamic scenes, emerging 4D reconstruction models aim to capture time-varying geometry and appearance directly from monocular inputs. Nonetheless, they still struggle to produce temporally consistent scene representations, which are essential for high-quality novel view synthesis across timesteps.

The key challenges in 4D scene reconstruction arise from two fundamental aspects: (1) designing a representation that efficiently captures both spatial and temporal variations, and (2) establishing an effective data setup that provides robust supervision. A naive representation like 4D point cloud fails to support seamless dynamic novel view synthesis, as it lacks the ability to handle occlusions and maintain temporal consistency. Similarly, a straightforward supervision scheme that relies on multi-view video datasets suffers from limited scalability, as such datasets are difficult to capture and often insufficient in diversity and quantity for large-scale training.

In this paper, we introduce GAMMA, a feed-forward model that reconstructs 4D Gaussian primitives from monocular videos. Built upon the 4D Gaussian Splatting representation, GAMMA naturally supports real-time dynamic novel view synthesis and achieves superior temporal modeling through fundamental temporal attributes such as the Gaussian timestep and Gaussian duration. GAMMA is a unified 4D reconstruction model that jointly estimates temporally consistent geometry, appearance, and motion directly from monocular inputs.
To this end, we design a dual-head architecture that disentangles the dynamic modeling of scene geometry and appearance. Both heads share a common backbone based on a large-scale Multi-View Transformer pretrained on extensive 3D reconstruction data. This backbone provides strong spatial reasoning capabilities and significantly benefits 4D reconstruction.

GAMMA is trained only on posed monocular videos and does not require multi-view video capture. We adopt a two-stage training pipeline that progressively learns geometry, appearance, and dynamics. In the first stage, GAMMA focuses on learning a foundational geometric scaffold and static appearance components that remain stable over time. Building on this foundation, the second stage keeps the lifespan constraint on the longest-lived Gaussians while releasing the rest to represent motion discontinuities, enabling accurate and robust modeling of detailed temporal variations in geometry, appearance, and motion. Through comprehensive learning of temporal attributes, GAMMA exhibits strong capability in representing both static backgrounds and highly dynamic instances, achieving high-fidelity and temporally consistent 4D scene reconstruction.

We train GAMMA on a large-scale dataset collected from both synthetic and real-world sources. Comprehensive evaluations across diverse benchmarks demonstrate that GAMMA consistently outperforms existing feed-forward reconstruction models in both quality and efficiency. Moreover, GAMMA exhibits strong generalization capability, achieving promising results on downstream tasks such as depth estimation without any task-specific training. Our main contributions can be summarized as follows.

\begin{itemize}
    \item We present GAMMA, a feed-forward approach for 4D Gaussian Splatting reconstruction from monocular videos within seconds. The predicted 4D Gaussians enable real-time novel view synthesis across timesteps and local viewpoints.

    \item We design a dual-head architecture that disentangles the dynamics of scene geometry and appearance. Both branches share a foundation transformer backbone pretrained at large scale on 3D reconstruction tasks, providing strong spatial reasoning capabilities that significantly enhance 4D reconstruction performance.

    \item We introduce a two-stage training pipeline that progressively learns 4D scene representations in an easy-to-hard manner. A selective lifespan constraint keeps most Gaussians persistent while allowing the rest to end early at motion discontinuities, leading to accurate and robust modeling of temporal dynamics.

    \item We evaluate GAMMA on 4D scene reconstruction under both synthetic and real-world datasets, and show our superiority over the state-of-the-art methods.
\end{itemize}

\section{Related Work}
\label{sec:related}
\subsection{Feed-Forward 3DGS Reconstruction}
Feed-forward architectures predict 3D Gaussians directly from images, removing the need for iterative optimization. Stereo-based methods~\cite{charatan23pixelsplat} leverage epipolar constraints between image pairs, while volumetric fusion approaches~\cite{chen2024mvsplat} aggregate multi-view information for geometric coherence; sparse-view variants~\cite{xu2024depthsplat} further exploit monocular depth priors. Splatter Image~\cite{szymanowicz24splatter} pushes this paradigm to a single RGB input, and follow-ups extend it to uncalibrated~\cite{ye2024noposplat} and online~\cite{wang2024freesplat} settings. Scaling this idea, GS-LRM~\cite{zhang2024gs} and GRM~\cite{xu2024grm} adopt large reconstruction model (LRM)~\cite{hong2023lrm} backbones, demonstrating that transformer-based feed-forward 3DGS scales favorably with data and parameters. Beyond feed-forward reconstruction, Gaussian Splatting has also been used to generate 3D content~\cite{zhou2024diffgs,zhang2025gap,zhang2026gaussiangrow} and to recover complete scenes from sparse views with video diffusion priors~\cite{tang2026vidsplat}. Neural distance fields remain a common representation for reconstructing~\cite{noda2024multipull,noda2025bijective} and generating~\cite{zhou2024udiff,zhou2026udfstudio} 3D shapes. Despite these advances, all of the above methods are confined to static scenes and do not support 4D reconstruction.

\subsection{4D Gaussian Splatting Reconstruction}
Building upon the real-time rendering capabilities of 3D Gaussian Splatting (3DGS)~\cite{kerbl3Dgaussians}, the community has explored several paradigms to extend this representation into the temporal domain. Early efforts establish frame-to-frame correspondences by tracking individual primitives~\cite{luiten2023dynamic}, while canonical-space formulations~\cite{xu2024longvolcap, guo2024motion, liang2024gaufre, lu2024gagaussian, yang2023deformable3dgs, Li_STG_2024_CVPR} model dynamics through learned deformations of static Gaussians. More recent works treat time as an intrinsic component of the scene representation. 4DGS~\cite{yang20244dgs} couples spatial parameters with motion descriptors via angular-space parameterization, and FreeTimeGS~\cite{wang2025freetimegs} allows primitives to appear and move freely across space and time for complex dynamics. To eliminate multi-view dependencies, monocular pipelines such as ProDyG~\cite{Chen2025ProDyG} and Shape of Motion~\cite{som2024} cascade pretrained modules for depth, optical flow, point tracking, and segmentation; however, this sequential design incurs heavy computation and suffers from compounding errors that degrade quality on challenging real-world scenes. All these methods rely on costly per-scene optimization, motivating a feed-forward alternative.

Extending the feed-forward paradigm to dynamic scenes remains an open problem, and prior efforts pursue distinct routes. L4GM~\cite{ren2024l4gm} regresses 4D Gaussians from multi-view video using an LRM-style backbone, but its reliance on dense multi-view inputs limits applicability to in-the-wild monocular footage. Some methods~\cite{xu20254dgt,lin2026movies} learn a transformer that maps monocular videos to 4D Gaussians directly, yet they degrade on long or fast-motion sequences. A parallel line leverages video generative priors: CAT4D~\cite{wu2024cat4d} synthesizes multi-view video via diffusion to enable 4D reconstruction, and Geo4D~\cite{jiang2025geo4d} repurposes video generators to recover 4D geometry; both are bounded by the fidelity and dynamics coverage of the underlying generators. Generative models can also produce 4D Gaussians directly, by decoding them from video diffusion latents~\cite{zhang2026aeon} or by generating animated objects natively~\cite{zhang2026tesla}. A third group reconstructs dynamic scenes through SfM/bundle-adjustment style estimation, e.g., MegaSaM~\cite{li2025megasam}, producing camera trajectories and dynamic point geometry rather than a renderable 4D representation. Feed-forward models likewise predict correspondence, 3D positions, and scene flow for queried points~\cite{chen2026uniquery4r}, or segment the regions that actually move under camera motion~\cite{jin2026morse}. In contrast, GAMMA learns a unified, temporally consistent 4D Gaussian representation directly from monocular videos in a single forward pass, supporting real-time novel view synthesis across timesteps without per-scene optimization or auxiliary cascaded modules.

\begin{figure*}[t!]
    \centering
    \includegraphics[width=1\linewidth]{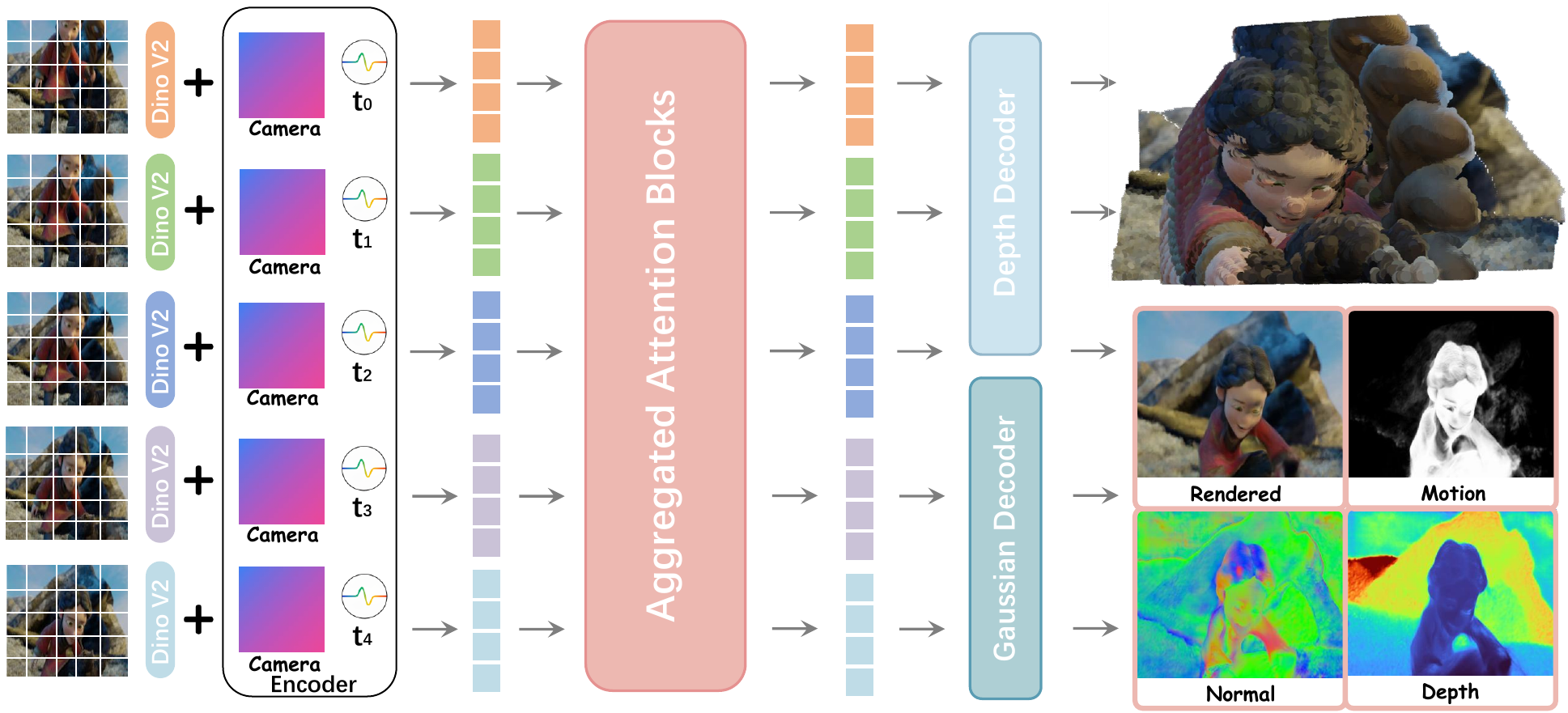}
    \vspace{-4mm}
    \caption{Given a monocular video sequence with T frames ($t_0$, $t_1$, ..., $t_{(T-1)}$), each frame is processed through a DINOv2 encoder to extract visual features, while a camera encoder embeds its camera parameters and timestep. The encoded features from all frames are passed through aggregated attention blocks that alternate between frame-wise and global attention to capture spatio-temporal information. The shared backbone features are then decoded through two parallel heads: a depth decoder that predicts per-frame depth maps, and a Gaussian decoder that predicts complete 4D Gaussian parameters including geometry, appearance, motion, and temporal attributes. The reconstructed 4D Gaussians enable real-time rendering of novel views across timesteps, producing rendered RGB images, depth maps, motion fields, and surface normals.}
    \label{fig:method}
    \vspace{-5mm}
\end{figure*}

\section{Method}
\label{sec:method}
We introduce \textbf{GAMMA}, a feed-forward framework that maps monocular videos to 4D Gaussian representations through spatio-temporal modeling. Given an input video $ V = \{I_t\}^T_{t=1} $ with $T$ frames, GAMMA reconstructs a set of dynamic 4D Gaussians $ G = \{g_i\}^{N}_{i=1} $ that jointly capture spatial structure and temporal dynamics. The model predicts the complete set of spatio-temporal Gaussian parameters in a single forward pass, enabling efficient and generalizable 4D reconstruction without iterative optimization. We begin by introducing the backbone architecture that extracts spatio-temporal features from monocular videos in Sec.~\ref{sec:3.1}. In Sec.~\ref{sec:3.2}, we present the dual-head decoding scheme that disentangles geometry and appearance modeling to predict the full 4D Gaussian parameters. We further introduce a two-stage training strategy and learning objectives in Sec.~\ref{sec:3.3}.

\subsection{Backbone Architecture}
\label{sec:3.1}
\noindent\textbf{Encoding.} GAMMA encodes both visual appearance and camera pose for each input frame. Following MapAnything~\cite{keetha2025mapanything}, we extract dense visual features $\mathbf{F}_t \in \mathbb{R}^{1024 \times \frac{H}{14} \times \frac{W}{14}}$ from each frame $I_t$ using a pretrained DINOv2~\cite{oquab2023dinov2} encoder, which provides robust semantic representations across diverse scenes.

To incorporate geometric information, we further encode the camera parameters associated with each frame. The camera rotation $\mathbf{R}_t$ is represented as a unit quaternion $\mathbf{q}_t \in \mathbb{R}^4$, and the camera translation $\mathbf{t}_t$ is normalized to obtain the translation direction $\hat{\mathbf{t}}_t$. We construct a ray direction map $\mathbf{U}_t \in \mathbb{R}^{H \times W \times 3}$ from camera intrinsics $\mathbf{K}_t$, mapping each pixel to its corresponding 3D ray direction. These ray directions are encoded by a convolutional network to produce spatial features $\mathbf{F}^U_t \in \mathbb{R}^{1024 \times \frac{H}{14} \times \frac{W}{14}}$, while the quaternion and translation direction are encoded into compact embeddings $\mathbf{F}^Q_t, \mathbf{F}^T_t \in \mathbb{R}^{1024}$ via MLPs.

We apply sinusoidal positional encoding to the timestep $t$ to capture temporal information, producing $\mathbf{E}^{time}_t$. All encoded components are aggregated as:
\begin{equation}
\mathbf{F}^E_t = \text{Flatten}\left(\mathbf{F}_t + \mathbf{F}^U_t + \mathbf{F}^Q_t + \mathbf{F}^T_t + \mathbf{E}^{time}_t\right),
\end{equation}
where the result is flattened into tokens $\mathbf{F}^E_t \in \mathbb{R}^{1024 \times \frac{HW}{196}}$ for subsequent processing.

\noindent\textbf{Information Sharing}. The encoded token features from all frames are passed through a shared transformer backbone to aggregate spatio-temporal information. Following recent practices in multi-view reconstruction~\cite{wang2025vggt}, we adopt an alternating attention scheme that processes features through two complementary modes. At each layer $l$, we alternate between frame-wise attention and global attention:
\begin{equation}
\mathbf{F}^{l} =
\begin{cases}
\operatorname{SelfAttn}_{\text{frame}}(\mathbf{F}^{\,l-1}), & \text{if } l \text{ is odd},\\
\operatorname{SelfAttn}_{\text{global}}(\mathbf{F}^{\,l-1}), & \text{if } l \text{ is even}.
\end{cases}
\end{equation}
where $\text{SelfAttn}_{\text{frame}}$ operates on tokens within each individual frame separately, while $\text{SelfAttn}_{\text{global}}$ attends across all frames jointly. This alternating design allows the model to efficiently process long video sequences while maintaining both spatial precision and temporal consistency.

The backbone consists of $L=24$ transformer layers, all implemented with self-attention without additional cross-attention modules. Through this architecture, features from different timesteps interact bidirectionally, enabling the model to learn consistent geometric and appearance representations across the video. Since temporal information has been explicitly encoded through positional embeddings at the input stage, we do not introduce additional temporal position encodings such as 3D RoPE within the backbone, keeping the architecture simple while maintaining strong temporal awareness. The output features $\mathbf{F}^S \in \mathbb{R}^{1024 \times \frac{THW}{196}}$ encode integrated spatio-temporal information, serving as input to the subsequent dual-head decoder for 4D Gaussian parameter prediction.

\subsection{Decoding for 4D Gaussian}
\label{sec:3.2}
\noindent\textbf{Modeling of 4DGS}. We model dynamic scenes through a collection of 4D Gaussian primitives~\cite{wang2025freetimegs}, where each primitive unifies geometric attributes with temporal dynamics. Each 4D Gaussian $g_i$ is parameterized by:
\begin{equation}
g_i = \{ \mathbf{x}_i, \mathbf{s}_i, \mathbf{r}_i, o_i, \mathbf{c}_i, t_i, l_i, \mathbf{v}_i, \boldsymbol{\omega}_i \}.
\end{equation}
Specifically, $\mathbf{x}_i \in \mathbb{R}^3$ indicates the center position, $\mathbf{s}_i \in \mathbb{R}^2$ defines anisotropic scaling along principal axes, and $\mathbf{r}_i \in \mathbb{R}^4$ encodes orientation as a unit quaternion. Base opacity $o_i \in [0,1]$ and color $\mathbf{c}_i \in \mathbb{R}^{3}$ determine the primitive's appearance. Temporally, four attributes govern primitive behavior over time. The Gaussian timestep $t_i \in [0, T]$ marks peak activity, while duration $l_i \in \mathbb{R}^+$ controls lifespan. Linear velocity $\mathbf{v}_i \in \mathbb{R}^3$ and angular velocity $\boldsymbol{\omega}_i \in \mathbb{R}^3$ (in angle-axis form) encode motion characteristics.

\noindent\textbf{2D Gaussian Primitives}. Following 2DGS~\cite{huang20242d}, each primitive is a flat disk whose two tangential axes are scaled by $\mathbf{s}_i$ and whose normal is given by $\mathbf{r}_i$. A disk has no thickness along its normal, so its center lies in the surface plane, and placing centers by unprojecting the supervised depth (Eq.~\ref{eq:depth}) introduces no bias, unlike for volumetric 3D Gaussians, whose centers need not lie on the surface. Each disk also carries an explicit normal, which the rendered normal maps read out directly (Sec.~\ref{sec:4.1}). 2D Gaussian disks have also been used to reconstruct reflective scenes~\cite{zhang2025materialrefgs}.

At query time $t$, opacity evolves via a temporal Gaussian centered at $t_i$:
\begin{equation}
\sigma_i=\sqrt{\frac{(l_i/2)^2}{-2\log(\epsilon)}},\qquad
o_i(t)=o_i \cdot \exp\left(-\frac{(t-t_i)^2}{2\sigma_i^{2}}\right),
\end{equation}
where $\epsilon = 0.05$ sets the threshold at duration boundaries, ensuring smooth fade-in and fade-out while maintaining full opacity at the temporal center. Spatial parameters follow a velocity-based motion model:
\begin{equation}
\mathbf{x}_i(t) = \mathbf{x}_i + \mathbf{v}_i \cdot (t - t_i),
\end{equation}
\begin{equation}
\mathbf{r}_i(t) = \mathbf{r}_i \otimes \mathrm{AxisAngle2Quat}(\boldsymbol{\omega}_i \cdot (t - t_i)),
\end{equation}
where $\otimes$ denotes quaternion multiplication. The scale $\mathbf{s}_i$ remains constant, preserving intrinsic shape.

While this linear motion formulation offers computational efficiency, it inherently assumes uniform velocity throughout the primitive's lifespan. Consequently, primitives cannot naturally model complex trajectories involving acceleration, deceleration, or directional changes. To address this limitation, we introduce a two-stage training strategy in Sec.~\ref{sec:3.3} that progressively refines the reconstruction.

\noindent\textbf{Dual-Head Decoding}. Building upon the spatio-temporal features $\mathbf{F}^S$ extracted by the backbone, we adopt a dual-head architecture to predict the complete set of 4D Gaussian parameters. This design leverages the strong geometric priors learned by pretrained 3D reconstruction models while extending them to handle dynamic scene modeling.

We inherit the depth prediction head from MapAnything~\cite{keetha2025mapanything}, which has been pretrained on large-scale 3D reconstruction datasets and demonstrates robust depth estimation capabilities across diverse scenes. For each input frame $I_t$, the depth head predicts a dense depth map $\mathbf{D}_t \in \mathbb{R}^{H \times W}$:
\begin{equation}
    \mathbf{D}_t = \mathrm{DepthHead}(\mathbf{F}_t^S),
\end{equation}
where $\mathbf{F}^S_t$ denotes the features corresponding to frame $t$. Given the camera intrinsics $\mathbf{K}_t$ and extrinsics $[\mathbf{R}_t | \mathbf{t}_t]$, we unproject each pixel $(u, v)$ with predicted depth $d_{uv}$ to obtain geometric centers.

The Gaussian head predicts all remaining 4D Gaussian attributes $\{\mathbf{s}_i, \mathbf{r}_i, o_i, \mathbf{c}_i$, $t_i, l_i, \mathbf{v}_i, \boldsymbol{\omega}_i\}$ for each 4D primitive with the geometric center initialized by the predicted depth. The dual-head design allows us to fully leverage pretrained geometric knowledge from the depth head while learning dynamic-specific attributes through the Gaussian head in an end-to-end manner.

\subsection{Training Objective and Strategy}
\label{sec:3.3}

\noindent\textbf{Training Strategy}. The flexibility of 4D Gaussian representations introduces a fundamental ambiguity: models can reconstruct dynamic scenes either through per-frame independent 3D Gaussians or through genuinely mobile 4D Gaussians with coherent motion. While both approaches achieve comparable rendering quality, only the latter captures meaningful motion patterns that are crucial for generalization and for supporting local novel view synthesis. We propose a two-stage training strategy that explicitly encourages coherent 4D motion while addressing the limitations of linear velocity formulation in 4DGS.

Without proper constraints, networks naturally degenerate toward per-frame reconstruction, as independent frame modeling provides a simpler optimization path than learning coherent trajectories. To address this issue, a straightforward solution is to regularize Gaussian lifespan $l_i$, penalizing brief appearances to encourage temporal persistence. However, this conflicts with the expressiveness of the linear velocity formulation in 4DGS, which cannot capture acceleration, deceleration, or directional changes. Primitives with long lifespans cannot simply disappear to model sudden stops without violating lifespan constraints, creating inherent tension between preventing degeneration and modeling motion complexity.

We resolve this through a progressive two-stage training strategy. Stage 1 enforces a uniform lifespan regularization across all Gaussians ($\mathcal{L}_{\text{life}}^{(1)}$ in Eq.~\ref{eq:life}), which encourages primitives to explain dynamics through consistent motion rather than temporal flickering. Stage 2 introduces selective regularization: the top 90\% of Gaussians ranked by their predicted lifespan in each forward pass remain regularized to maintain persistent motion, while the bottom 10\% are freed from constraints to model motion discontinuities ($\mathcal{L}_{\text{life}}^{(2)}$ in Eq.~\ref{eq:life}). This strategy ensures temporal coherence while providing necessary modeling flexibility.

\noindent\textbf{Training Objective.} We optimize GAMMA with a composite loss balancing rendering quality, geometric accuracy, and temporal coherence:
\begin{equation}
\mathcal{L} = \mathcal{L}_{\text{render}} + \lambda_{\text{depth}} \mathcal{L}_{\text{depth}} + \lambda_{\text{reg}} \mathcal{L}_{\text{reg}}.
\end{equation}

\noindent\textit{Rendering Loss.} We combine L1, SSIM, and perceptual losses for photometric supervision:
\begin{equation}
\mathcal{L}_{\text{render}} = \lambda_{L1} \mathcal{L}_{L1} + \lambda_{\text{SSIM}} \mathcal{L}_{\text{SSIM}} + \lambda_{\text{LPIPS}} \mathcal{L}_{\text{LPIPS}}.
\end{equation}

\noindent\textit{Depth Supervision.} We supervise predicted depth maps with ground-truth depth, or with MoGe-2~\cite{wang2025moge2} pseudo-depth for datasets without it:
\begin{equation}
\mathcal{L}_{\text{depth}} = \frac{1}{THW} \sum_{t=1}^{T} \sum_{u,v} \left\| D_t(u,v) - \hat{D}_t(u,v) \right\|_1.
\label{eq:depth}
\end{equation}

\noindent\textit{Motion Regularization.} We regularize Gaussian lifespan and velocities to encourage physically plausible dynamics:
\begin{equation}
\mathcal{L}_{\text{reg}} = \mathcal{L}_{\text{life}} + \lambda_v \mathcal{L}_v + \lambda_\omega \mathcal{L}_\omega.
\end{equation}
The lifespan regularization adapts across training stages. In Stage 1, we uniformly penalize all Gaussians to establish coherent trajectories, while in Stage 2, we selectively regularize only the top 90\% longest-lived Gaussians, freeing the remaining 10\% to model motion discontinuities:
\begin{equation}
\mathcal{L}_{\text{life}}^{(1)} = \frac{1}{N} \sum_{i=1}^{N} \frac{1}{l_i}, \quad
\mathcal{L}_{\text{life}}^{(2)} = \frac{1}{|\mathcal{T}_{90}|} \sum_{i \in \mathcal{T}_{90}} \frac{1}{l_i}.
\label{eq:life}
\end{equation}
Motivated by 4DGT~\cite{xu20254dgt}, we adopt velocity regularization to constrain linear and angular motion magnitudes:
\begin{equation}
\mathcal{L}_v = \frac{1}{N} \sum_{i=1}^{N} \|\mathbf{v}_i\|_2^2, \quad \mathcal{L}_\omega = \frac{1}{N} \sum_{i=1}^{N} \|\boldsymbol{\omega}_i\|_2^2.
\end{equation}
Both velocity terms average over all $N$ primitives in both stages, and only the scope of the lifespan term changes between stages, since ending a lifespan early never requires moving fast.

\section{Experiments}

\begin{table*}[t]
  \centering
  \caption{Quantitative evaluation on NVIDIA Dynamic Scenes, DyCheck, and DynamicReplica datasets.}
  \label{table:merged_results}
  \vspace{-0.2cm}
  \resizebox{\textwidth}{!}{
    \setlength{\tabcolsep}{8pt}
    \begin{tabular}{l|cc|cc|ccc}
      \toprule
      & \multicolumn{2}{c|}{NVIDIA Dynamic Scenes} & \multicolumn{2}{c|}{DyCheck} & \multicolumn{3}{c}{DynamicReplica} \\
      \cmidrule(lr){2-3} \cmidrule(lr){4-5} \cmidrule(lr){6-8}
      Method & PSNR$\uparrow$ & LPIPS$\downarrow$ & PSNR$\uparrow$ & LPIPS$\downarrow$ & PSNR$\uparrow$ & LPIPS$\downarrow$ & RMSE$\downarrow$ \\
      \midrule
      L4GM~\cite{ren2024l4gm} & 13.68 & 0.595 & 11.34 & 0.628 & 14.02 & 0.490 & 2.075 \\
      4DGT~\cite{xu20254dgt} & 14.99 & 0.627 & 15.66 & 0.438 & 18.08 & 0.410 & 0.996 \\
      \midrule
      Ours & \textbf{17.70} & \textbf{0.324} & \textbf{16.39} & \textbf{0.380} & \textbf{20.10} & \textbf{0.268} & \textbf{0.152} \\
      \bottomrule
    \end{tabular}
  }
  \vspace{-0.4cm}
\end{table*}

\begin{figure*}[t!]
    \centering
    \includegraphics[width=1\linewidth]{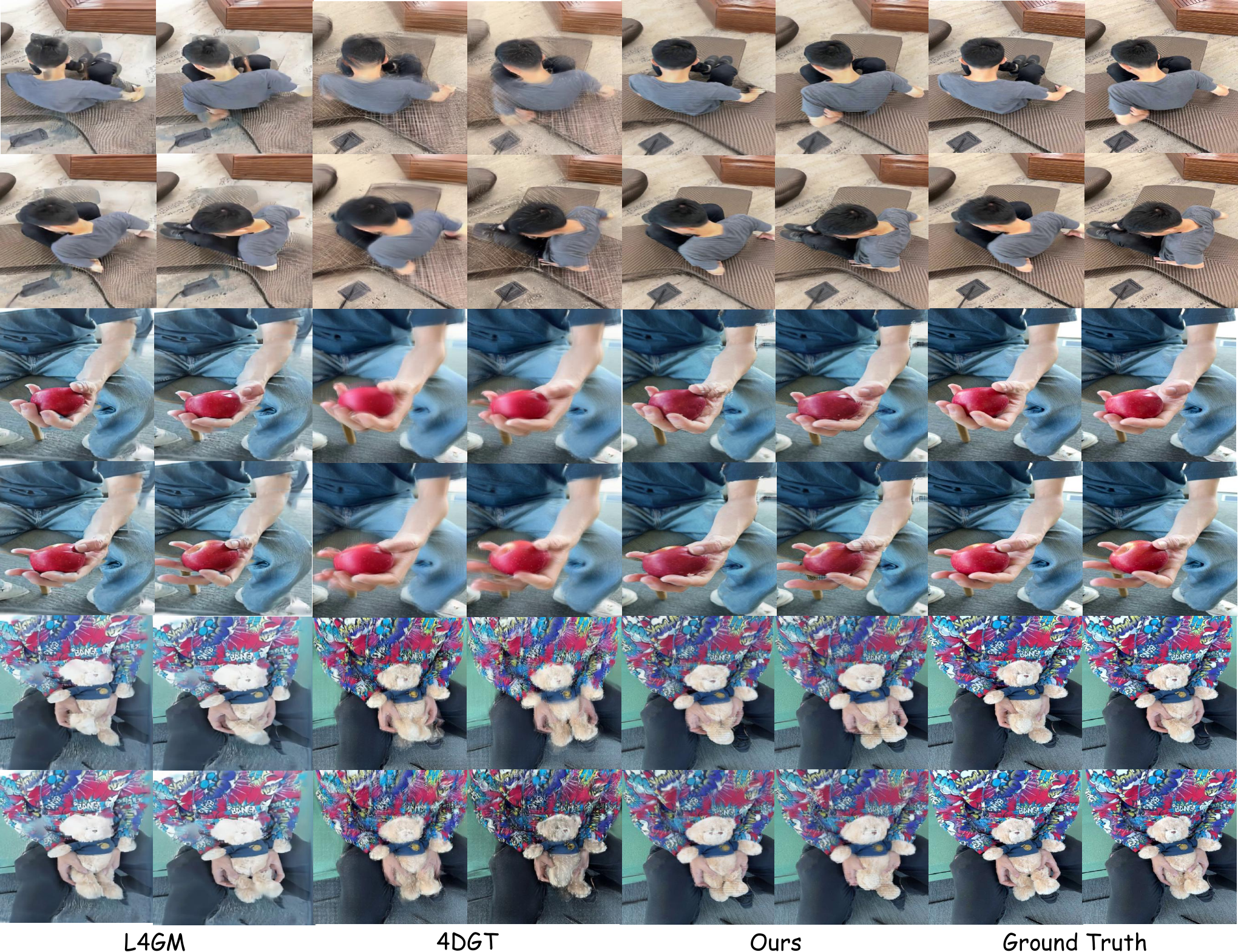}
    \vspace{-0.5cm}
    \caption{Qualitative results on the DyCheck dataset.}
    \label{fig:dycheck}
    \vspace{-0.4cm}
\end{figure*}

\textbf{Metrics and Baselines.} We evaluate reconstruction quality using two standard metrics. PSNR measures pixel-level accuracy as $\text{PSNR} = 10 \log_{10}(\text{MAX}^2/\text{MSE})$, where higher values indicate better fidelity. LPIPS computes perceptual distance in deep feature space, with lower values reflecting better perceptual quality. On DynamicReplica, we additionally report the RMSE of depth rendered from the reconstructed Gaussians.
We compare against two state-of-the-art feed-forward methods: L4GM~\cite{ren2024l4gm}, which leverages large-scale pretraining for 4D Gaussian reconstruction, and 4DGT~\cite{xu20254dgt}, which learns 4D Gaussians from monocular videos using transformers.

\subsection{Dynamic Scene View Synthesis}
\label{sec:4.1}

\noindent\textbf{DyCheck Dataset}.
The DyCheck dataset~\cite{gao2022dynamic} provides a challenging benchmark for dynamic scene reconstruction, featuring real-world sequences captured with iPhone cameras. These sequences exhibit diverse dynamic content including object deformations, camera movements, and complex scene interactions, along with realistic lighting variations and motion blur inherent in casual video capture. Following the evaluation protocol of 4DGT~\cite{xu20254dgt}, Tab.~\ref{table:merged_results} compares GAMMA with L4GM~\cite{ren2024l4gm} and 4DGT on this dataset. GAMMA outperforms both baselines in PSNR and LPIPS, demonstrating consistent reconstruction quality on challenging real-world scenarios. The visual comparison in Fig.~\ref{fig:dycheck} shows that GAMMA handles rapid motion and complex lighting conditions without the artifacts and inconsistencies that affect the baselines.

\noindent\textbf{NVIDIA Dynamic Scenes Dataset}.
We evaluate GAMMA on the NVIDIA Dynamic Scenes dataset~\cite{Yoon2020NovelViewSynthesisDynamicScenes} following standard protocols. As shown in Tab.~\ref{table:merged_results}, GAMMA consistently outperforms L4GM~\cite{ren2024l4gm} and 4DGT~\cite{xu20254dgt} in PSNR and LPIPS. Qualitatively (see Fig.~\ref{fig:nvidia} in Appendix), while baselines exhibit blur and ghosting, GAMMA delivers sharper reconstructions and superior temporal consistency. This is driven by our dual-head architecture and two-stage training, which effectively disentangles geometry from appearance to handle both persistent and discontinuous motions.

\begin{figure*}[t!]
    \centering
    \includegraphics[width=1\linewidth]{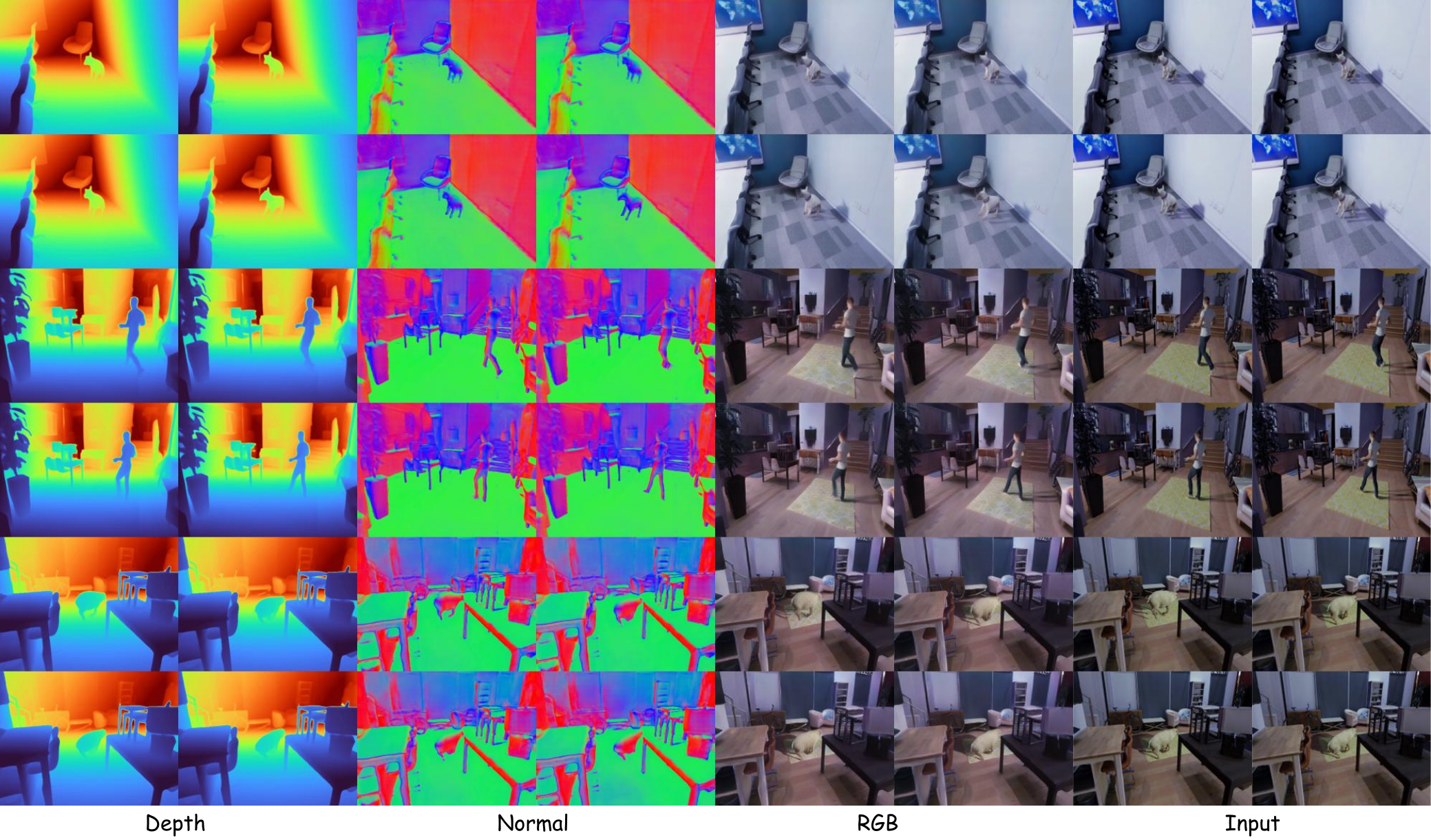}
    \vspace{-0.5cm}
    \caption{Visualization of depth and normal maps on DynamicReplica.}
    \label{fig:geometric}
    \vspace{-0.8cm}
\end{figure*}

\noindent\textbf{DynamicReplica Dataset}. To further assess robustness in synthetic indoor environments, we evaluate on the DynamicReplica dataset~\cite{karaev2023dynamicstereo}. Tab.~\ref{table:merged_results} shows that GAMMA achieves state-of-the-art performance in both rendering quality and depth accuracy. Visually, GAMMA yields sharper results and better temporal alignment compared to the oversmoothed reconstructions from baselines (see Fig.~\ref{fig:dynamicreplica}, Appendix). Beyond appearance, Fig.~\ref{fig:geometric} highlights our model's geometric fidelity. GAMMA recovers geometrically coherent depth maps with sharp boundaries, even for challenging regions like articulated limbs and rapid body movements. The normal maps further confirm that our approach faithfully captures fine-grained local geometry and smooth surface transitions, underscoring the efficacy of our 4D representation in complex dynamic settings.

\noindent\textbf{Qualitative Results on DAVIS}. To further evaluate the generalization capability of GAMMA, we apply our model directly to videos from the DAVIS dataset~\cite{Perazzi_CVPR_2016}, a widely-used benchmark featuring diverse real-world dynamic scenes. Since DAVIS does not provide multi-view ground truth, we present qualitative results only. Importantly, none of the DAVIS sequences are included in our training set, making this a pure zero-shot evaluation.

\begin{figure}[t!]
    \centering
    \includegraphics[width=1\linewidth]{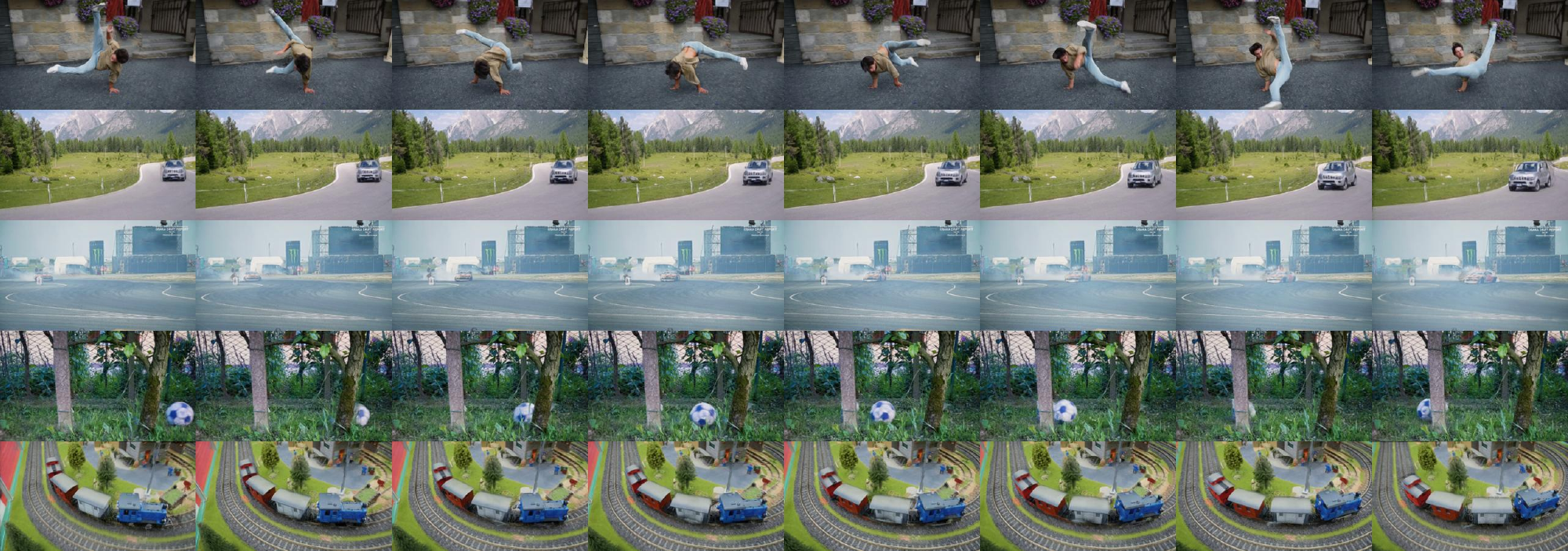}
    \vspace{-0.6cm}
    \caption{Qualitative results on the DAVIS dataset.}
    \label{fig:davis}
    \vspace{-0.2cm}
\end{figure}

As shown in Fig.~\ref{fig:davis}, we visualize the rendered RGB images from different scenes. The results confirm that GAMMA generalizes well to unseen real-world videos with diverse dynamic content, producing temporally consistent renderings without any scene-specific optimization or fine-tuning.

\subsection{Ablation Study}
\label{sec:4.2}

\begin{figure}[h]
    \centering
    \includegraphics[width=1\linewidth]{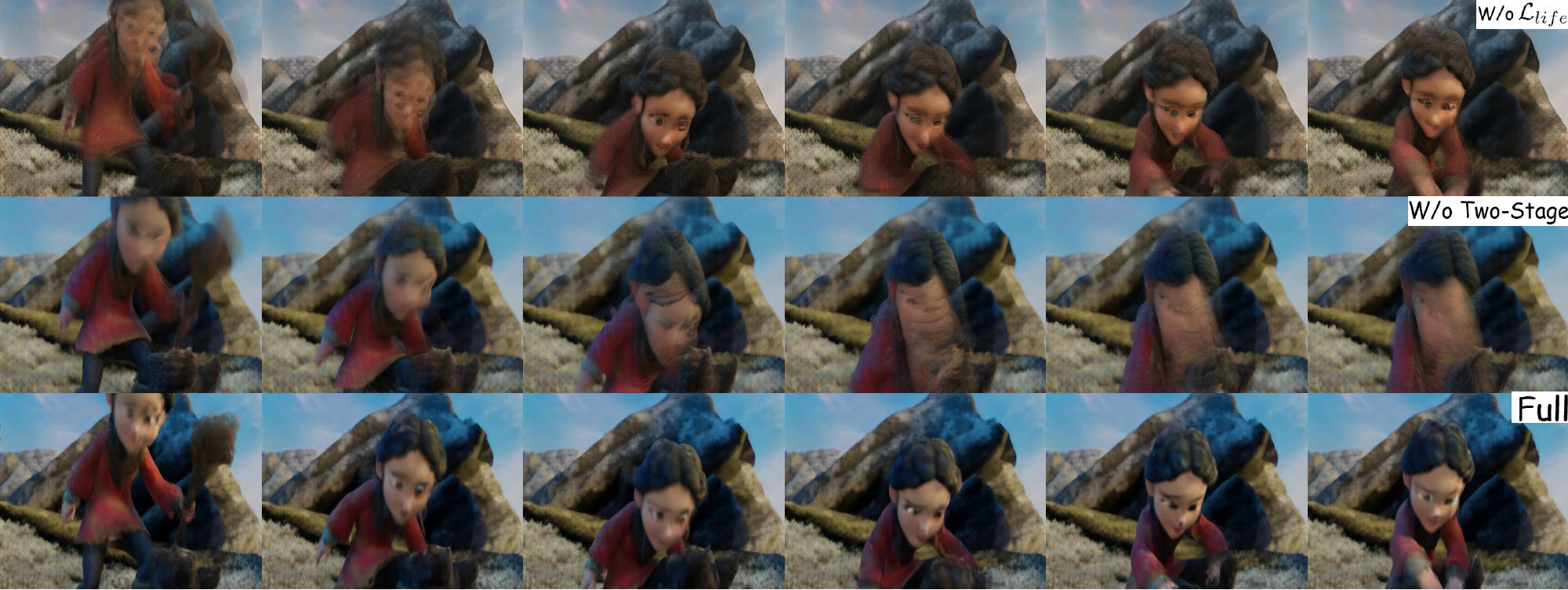}
    \vspace{-0.6cm}
    \caption{Qualitative ablation of lifespan regularization and two-stage training.}
    \label{fig:ablation}
    \vspace{-0.5cm}
\end{figure}

We validate our core components on the DyCheck Dataset (Tabs.~\ref{tab:ablation} and~\ref{tab:resolution}), using all seven sequences with 25 input frames from each 50-frame clip, which gives slightly higher numbers than the six-sequence protocol of Tab.~\ref{table:merged_results}. Without $\mathcal{L}_{\text{life}}$, the model collapses into per-frame 3DGS as independent optimization is inherently easier than learning coherent 4D motion, resulting in severe temporal flickering and ghosting (Fig.~\ref{fig:ablation}, top).

\begin{table}[h]
  \centering
  \footnotesize
  \vspace{-0.25cm}
  \begin{minipage}[b]{0.57\linewidth}
    \centering
    \caption{Ablations on key designs.}
    \label{tab:ablation}
    \begin{tabular}{l|cc}
      \toprule
      Configuration & PSNR$\uparrow$ & LPIPS$\downarrow$ \\
      \midrule
      No lifespan reg.\ ($\lambda_{\text{life}}{=}0$) & 13.70 & 0.605 \\
      + Uniform lifespan reg.\ (Stage 1 only) & 9.93 & 0.640 \\
      + Two-stage selective reg.\ (full) & \textbf{16.68} & \textbf{0.330} \\
      \bottomrule
    \end{tabular}
  \end{minipage}\hfill
  \begin{minipage}[b]{0.39\linewidth}
    \centering
    \caption{Different input resolutions on DyCheck; $378\times518$ is our default.}
    \label{tab:resolution}
    \begin{tabular}{l|cc}
      \toprule
       & PSNR$\uparrow$ & LPIPS$\downarrow$ \\
      \midrule
      518$\times$518 & \textbf{16.72} & 0.339 \\
      378$\times$784 & 16.33 & 0.373 \\
      378$\times$518 & 16.68 & \textbf{0.330} \\
      \bottomrule
    \end{tabular}
  \end{minipage}
  \vspace{-0.25cm}
\end{table}

While introducing $\mathcal{L}_{\text{life}}$ enforces temporal persistence, uniform regularization struggles to represent motion discontinuities (e.g., stopping or transient events) due to the constraints of linear motion modeling. It is even worse than no regularization: under linear velocity, a primitive can represent a sudden stop only by ending its lifespan, so a persistent primitive moves through the discontinuity instead. Our two-stage strategy addresses this by selectively relaxing constraints in Stage 2, enabling sharp reconstruction of both persistent structures and sudden motion changes (Fig.~\ref{fig:ablation}, bottom). These results confirm that the synergy between lifespan regularization and two-stage training is essential for high-fidelity 4D modeling.

We evaluate GAMMA across various input resolutions to assess its stability (Tab.~\ref{tab:resolution}). Our method maintains consistently strong performance in PSNR and LPIPS with only marginal fluctuations across all settings. This robustness suggests that GAMMA is insensitive to resolution choices, eliminating the need for meticulous per-scene tuning—a significant advantage for diverse real-world applications where input quality often varies.

\section{Conclusion}
\label{sec:conclusion}
We present GAMMA, a feed-forward model that reconstructs 4D Gaussian Splatting from monocular videos within seconds, enabling real-time dynamic novel view synthesis across timesteps and viewpoints. Through a dual-head architecture that disentangles geometry and appearance modeling, a pretrained transformer backbone with strong spatial reasoning capabilities, and a two-stage training strategy with selective lifespan regularization, GAMMA achieves accurate modeling of both persistent motion and sudden discontinuities. Extensive experiments demonstrate that GAMMA substantially outperforms existing methods in reconstruction quality and efficiency, while exhibiting strong generalization to unseen real-world videos. GAMMA represents a significant step toward practical 4D scene reconstruction, opening new possibilities for applications in VR/AR, film production, and robotics.

\begin{ack}
This work was partially supported by Deep Earth Probe and Mineral Resources Exploration -- National Science and Technology Major Project (2024ZD1003405) and the National Natural Science Foundation of China (62272263).
\end{ack}

\bibliographystyle{ieee_fullname}
\bibliography{main}

\newpage
\appendix
\section{More Implementation Details}

\noindent\textbf{Training Datasets and Details}. We train GAMMA on a diverse collection of monocular video datasets including PointOdyssey~\cite{zheng2023point}, DynamicReplica~\cite{karaev2023dynamicstereo}, OmniWorld-Game~\cite{zhou2025omniworld}, TartanAir~\cite{tartanair2020iros}, SAIL-VOS 3D~\cite{HuCVPR2021}, Spring~\cite{Mehl2023_Spring} and Ego-Exo4D~\cite{grauman2024ego}. To ensure balanced training and enhance the model's ability to learn Gaussian motion, we apply dataset-specific resampling strategies.
For datasets without ground-truth depth, we use MoGe-2~\cite{wang2025moge2} to estimate depth as supervision.

We trained GAMMA on 64 NVIDIA A800 GPUs. The transformer backbone is initialized with pretrained weights from MapAnything \cite{keetha2025mapanything}, inheriting strong spatial reasoning capabilities from large-scale 3D reconstruction pretraining. Our two-stage training employs distinct optimization schedules and loss configurations. In Stage 1, we set loss weights as: $\lambda_{depth} = 0.1, \lambda_{L1} = 1.0, \lambda_{SSIM} = 0.2, \lambda_{LPIPS} = 2.0, \lambda_{v} = \lambda_{\omega} = 0.5, \lambda_{life} = 1.0$. This stage focuses on learning geometric structures and motion awareness. Stage 2 introduces selective lifespan regularization on the top 90\% longest-lived Gaussians while keeping other loss weights unchanged. The complete training takes approximately 7 days. By utilizing bfloat16 precision along with gradient checkpointing, we are able to significantly reduce memory requirements and support efficient training.

\subsection{Training Data Preparation.}
We train GAMMA on a diverse collection of monocular video datasets including PointOdyssey~\cite{zheng2023point}, TartanAir~\cite{tartanair2020iros}, DynamicReplica~\cite{karaev2023dynamicstereo}, OmniWorld-Game~\cite{zhou2025omniworld}, SAIL-VOS 3D~\cite{HuCVPR2021}, Spring~\cite{Mehl2023_Spring}, and Ego-Exo4D~\cite{grauman2024ego}, which cover both synthetic and real-world scenarios with varying scene complexities and motion patterns. Tab.~\ref{tab:dataset} summarizes the detailed characteristics of each dataset, including their properties such as dynamic content, pose availability, depth annotations, real or synthetic nature, as well as their number of scenes and the resampling factors applied during training. For datasets without ground-truth depth annotations such as Ego-Exo4D, we employ MoGe-2~\cite{wang2025moge2} to generate monocular depth estimates as pseudo-supervision, with a reduced depth loss weight of $\lambda_{\text{depth}} = 0.05$ compared to $\lambda_{\text{depth}} = 0.1$ for ground-truth depth. To ensure balanced training and enhance the model's ability to learn motion patterns, we apply dataset-specific resampling strategies where datasets with fewer scenes or richer motion dynamics receive higher resampling weights. During training, we randomly sample continuous sequences of $T=24$ frames from each video and apply standard color jittering for augmentation while deliberately avoiding spatial transformations that would invalidate the camera pose annotations.

\begin{table*}[ht!]
\centering
\caption{More Implementation Details about Training Dataset.}
\vspace{-0.3cm}
\label{tab:dataset}
\resizebox{\textwidth}{!}{
\begin{tabular}{lcccccc}
\hline
\textbf{Dataset} & \textbf{Dynamic?} & \textbf{Pose?} & \textbf{Depth?} &  \textbf{Real?} & \textbf{\#Scenes} & \textbf{\#Resampled} \\
\hline
PointOdyssey~\cite{zheng2023point} & $\checkmark$ & $\checkmark$ & $\checkmark$ & $\times$ & 0.1K & 100$\times$ \\
TartanAir~\cite{tartanair2020iros} & $\checkmark$ & $\checkmark$ & $\checkmark$ &  $\times$ & 0.5k & 50$\times$\\
DynamicReplica~\cite{karaev2023dynamicstereo}  & $\checkmark$ & $\checkmark$ &  $\checkmark$ & $\times$ & 0.5K & 20$\times$\\
OmniWorld-Game~\cite{zhou2025omniworld}  & $\checkmark$ & $\checkmark$ & $\checkmark$  & $\times$ & 0.06k & 100$\times$\\
SAIL-VOS 3D~\cite{HuCVPR2021}  & $\checkmark$ & $\checkmark$ & $\checkmark$ & $\times$  & 0.16K & 50$\times$\\
Spring~\cite{Mehl2023_Spring}  & $\checkmark$ & $\checkmark$ & $\checkmark$ & $\times$ &  0.03K & 1000$\times$\\
Ego-Exo4D~\cite{grauman2024ego}  & $\checkmark$ & $\checkmark$ & $\times$  & $\checkmark$ & 4.2K & 1$\times$ \\
\hline
\end{tabular}
}
\vspace{-0.3cm}
\end{table*}

\subsection{Training Details}
We train GAMMA on 64 NVIDIA A800 GPUs for approximately 7 days using a two-stage training strategy, where the transformer backbone is initialized with pretrained weights from MapAnything \cite{keetha2025mapanything} to leverage strong spatial reasoning capabilities learned from large-scale 3D reconstruction tasks. To enable efficient large-scale training, we employ bfloat16 mixed precision along with gradient checkpointing, which significantly reduces memory consumption while maintaining numerical stability.

The first training stage focuses on establishing geometric structures and static appearance components that remain stable over time, running for 100K iterations with loss weights configured as $\lambda_{\text{depth}} = 0.1$, $\lambda_{L1} = 1.0$, $\lambda_{\text{SSIM}} = 0.2$, $\lambda_{\text{LPIPS}} = 2.0$, $\lambda_v = \lambda_\omega = 0.5$, and $\lambda_{\text{life}} = 1.0$. During this stage, we apply uniform lifespan regularization $\mathcal{L}^{(1)}_{\text{life}} = \frac{1}{N}\sum_{i=1}^N \frac{1}{l_i}$ across all Gaussians to encourage temporal persistence and prevent the model from degenerating into per-frame 3D reconstruction. We optimize the model using AdamW with a learning rate of $1 \times 10^{-4}$ and weight decay of $0.01$, following a cosine learning rate schedule that includes 5K warmup steps for stable initialization.

Building upon this foundation, the second stage introduces selective lifespan regularization to enable accurate modeling of motion discontinuities while preserving temporal coherence for persistent structures. Specifically, we rank the Gaussians by their predicted lifespan in each forward pass and apply the regularization $\mathcal{L}^{(2)}_{\text{life}} = \frac{1}{|\mathcal{T}_{90}|}\sum_{i\in\mathcal{T}_{90}} \frac{1}{l_i}$ only to the top 90\% longest-lived Gaussians, thereby freeing the remaining 10\% from lifespan constraints to capture sudden stops and transient events. All other loss weights remain unchanged, while this stage runs for an additional 50K iterations with a reduced learning rate of $5 \times 10^{-5}$ to ensure stable convergence. Throughout both training stages, we apply gradient clipping with a maximum norm of 1.0 to prevent gradient explosion.

\subsection{Model Architecture}
We adopt a hierarchical encoder-decoder model based on a DINOv2~\cite{oquab2023dinov2} Vision Transformer that processes multi-frame posed inputs from a monocular video. These inputs are encoded into a unified feature space, fused through a aggregated attention transformer, and decoded using a DPT-style architecture with multi-scale fusion, enabling end-to-end learning from images to dynamic 4D Gaussian representations, as illustrated in Tab.~\ref{tab:architecture}.

\begin{table*}[ht!]
\centering
\caption{Model Architecture Overview.}
\vspace{-0.3cm}
\label{tab:architecture}
\resizebox{\textwidth}{!}{
\begin{tabular}{l|l|c|c|l}
\toprule
\textbf{Module} & \textbf{Component} & \textbf{Input Dim} & \textbf{Output Dim} & \textbf{Key Parameters} \\
\midrule
Image Encoder & DINOv2 ViT & $3\times H\times W$ & $1024\times\frac{H}{14}\times\frac{W}{14}$ & 24 blocks, patch size $14\times14$ \\
\midrule
Dense Encoders
& Ray Directions & $3\times H\times W$ & 1024 & Unshuffle + 2 ResBlocks \\
\midrule
Global Encoders & Camera & 4/3/1 & 1024 & 4-layer MLP (quat/trans) \\
\midrule
Fusion & Multi-View Attention & 1024 & 768 & 24 self-attention blocks \\
\midrule
DPT Decoder & Feature Pyramid + Refinement & 768 & 256 & 4-scale hierarchical fusion \\
\midrule
Dense Head & Regression & 256 & 6 & Conv $256\rightarrow128\rightarrow6$ \\
\midrule
\multirow{2}{*}{GS Head}
& Base Features & 256 & 41 & Conv $256\rightarrow128\rightarrow41$ \\
& Attribute MLPs & 41 & 1/3/4/16/8 & 12-layer MLPs (opacity/scale/rot/SH/etc.) \\
\bottomrule
\end{tabular}
}
\vspace{-0.3cm}
\end{table*}

\subsection{Evaluation Details}
\label{sec:eval_details}
We employ a comprehensive set of quantitative metrics to assess 4D reconstruction and novel view synthesis quality from complementary perspectives. PSNR measures pixel-level reconstruction accuracy as $\text{PSNR} = 10 \log_{10}(\text{MAX}^2/\text{MSE})$, where higher values indicate better fidelity in capturing fine-grained details. LPIPS evaluates perceptual similarity by computing distances in deep feature space extracted from pretrained networks, with lower scores reflecting stronger alignment with human perception of image quality. While PSNR quantifies low-level pixel accuracy, LPIPS provides crucial insights into perceptual realism by capturing high-level semantic and structural similarities that better correlate with visual quality as perceived by human observers. This combination ensures robust evaluation across diverse dynamic scenes and viewpoint variations.

We provide the exact evaluation settings used in all benchmarks for reproducibility. For each dataset, we follow the official train/test split. Unless otherwise noted, all images are resized to $378 \times 518$ resolution before inference, and quantitative metrics are computed at the native benchmark resolution after rendering. We report PSNR and LPIPS for novel-view synthesis, and additionally report depth RMSE on DynamicReplica. LPIPS is computed using the VGG backbone from the official implementation. No test-time optimization is used.

For NVIDIA Dynamic Scenes~\cite{Yoon2020NovelViewSynthesisDynamicScenes}, we evaluate on all views per sequence and average over all timesteps. For DyCheck~\cite{gao2022dynamic}, we follow 4DGT~\cite{xu20254dgt} and compute metrics on masked foreground regions. For DynamicReplica~\cite{karaev2023dynamicstereo}, we report both rendering and geometric metrics using the official camera trajectories and evaluation split.

On DyCheck, Tab.~\ref{table:merged_results} follows the protocol of 4DGT, which evaluates six sequences, excluding \emph{wheel}, with 64 input frames from each 128-frame clip. Since 4DGT does not report results on NVIDIA Dynamic Scenes, we evaluate its official checkpoint under our protocol. Although GAMMA is trained on clips of $T=24$ frames, every result in this paper is obtained with a single forward pass over the full input clip, without sliding windows, keyframe sampling, or autoregressive buffers. Nothing in the model is tied to a particular $T$: attention is agnostic to the sequence length, both heads act per token, and the sinusoidal timestep embedding remains defined at indices never seen during training, unlike a learned embedding table.

\section{More Results}
\subsection{More Visualization}
\begin{figure*}[t!]
    \centering
    \includegraphics[width=1\linewidth]{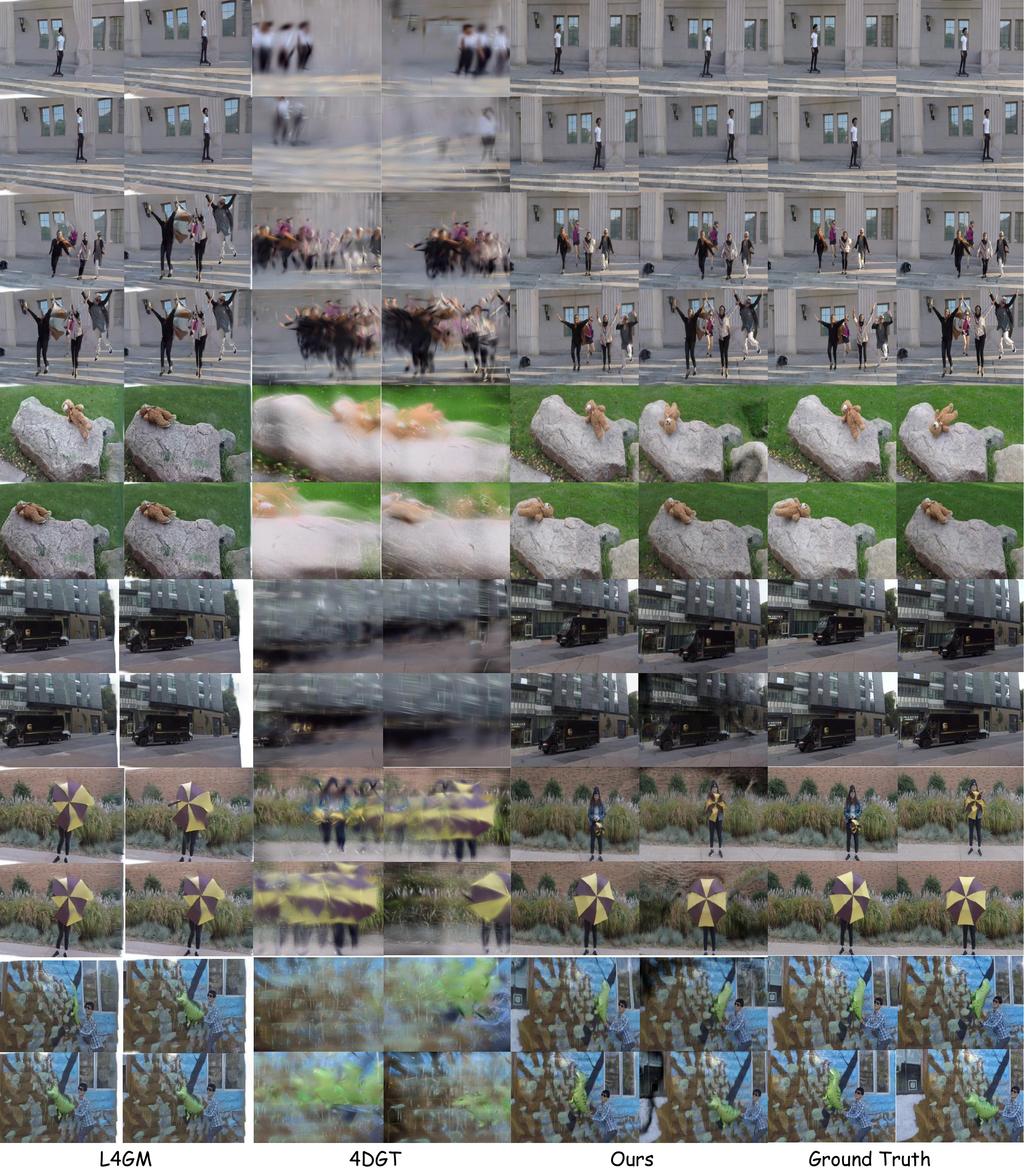}
    \vspace{-6mm}
    \caption{We compare our method against L4GM~\cite{ren2024l4gm} and 4DGT~\cite{xu20254dgt} on view synthesis for dynamic scenes under the NVIDIA Dynamic Scenes dataset. Our method produces significantly sharper reconstructions with better temporal consistency and fewer artifacts compared to baseline methods.}
    \label{fig:nvidia}
    \vspace{-4mm}
\end{figure*}

\begin{figure*}[t!]
    \centering
    \includegraphics[width=1\linewidth]{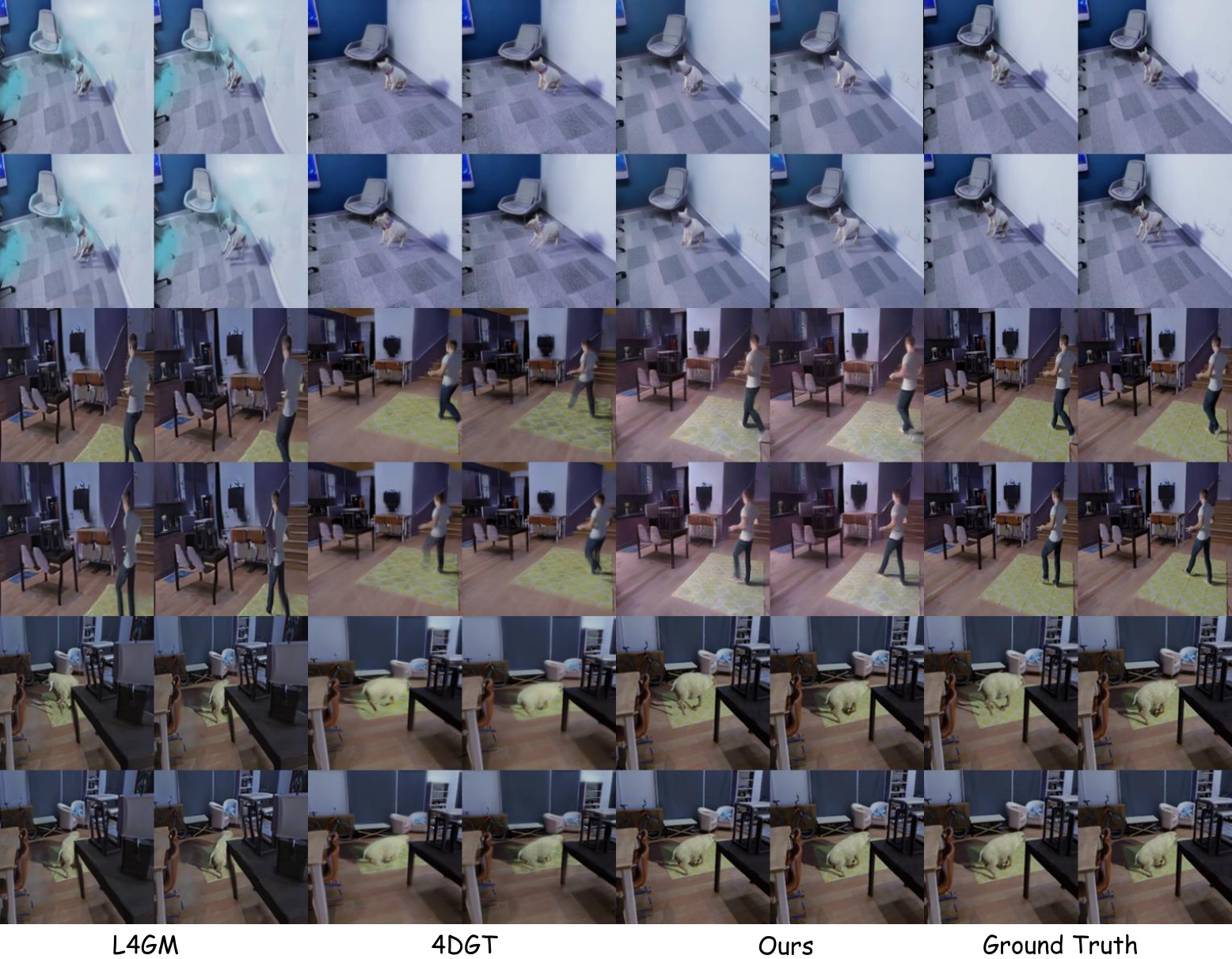}
    \caption{Qualitative results on DynamicReplica test dataset.}
    \label{fig:dynamicreplica}
\end{figure*}

We show the qualitative comparisons against baselines under the NVIDIA Dynamic Scenes dataset and the DynamicReplica test dataset in Fig.~\ref{fig:nvidia} and Fig.~\ref{fig:dynamicreplica}. GAMMA consistently outperforms state-of-the-art methods like L4GM~\cite{ren2024l4gm} and 4DGT~\cite{xu20254dgt}, delivering significantly sharper high-frequency details and superior temporal coherence. These improvements are especially pronounced in regions characterized by rapid motion, where baselines frequently suffer from severe blur and ghosting artifacts. These results collectively underscore GAMMA's robustness and generalizability when handling diverse real-world scenarios with complex motion patterns.

\subsection{Additional Ablations}
\label{sec:more_ablation}
\noindent\textbf{Backbone Initialization}. To test whether the training strategy depends on the MapAnything weights, we retrain GAMMA from a Depth Anything 3~\cite{lin2026da3} initialization under a reduced-scale schedule (2 datasets, 30K iterations). The ranking of Tab.~\ref{tab:ablation} is preserved (Tab.~\ref{tab:more_ablation}a): the full schedule performs best (12.55 PSNR), ahead of uniform regularization (10.85) and no regularization (9.76).

\noindent\textbf{Regularization Threshold}. Tab.~\ref{tab:more_ablation}b varies the percentage $k$ of longest-lived Gaussians kept under the lifespan prior in Stage 2. Any $k$ between 80\% and 95\% performs within 0.23~dB, and only the extremes fail, for opposite reasons: with no primitive regularized, temporal coherence is lost, and with all regularized, no primitive can end early. Since Gaussians are ranked by predicted lifespan in each forward pass, $k$ only bounds how many primitives may escape the prior; in practice, 2.8\% become short-lived on static sequences and 9.4\% under rapid motion.

\begin{table}[ht!]
\centering
\caption{Additional ablations on DyCheck (PSNR$\uparrow$). (a) Lifespan regularization with a Depth Anything 3 initialization, reduced-scale run. (b) Percentage $k$ of longest-lived Gaussians kept under the lifespan prior (MapAnything initialization, full schedule). Same setting as Tab.~\ref{tab:ablation}.}
\label{tab:more_ablation}
\begin{minipage}[c]{0.48\linewidth}
\centering
\resizebox{\linewidth}{!}{
\begin{tabular}{l|c}
\toprule
(a) Configuration & DA3 \\
\midrule
No lifespan reg.\ ($\lambda_{\text{life}}{=}0$) & 9.76 \\
+ Uniform lifespan reg.\ (Stage 1 only) & 10.85 \\
+ Two-stage selective reg.\ (full) & \textbf{12.55} \\
\bottomrule
\end{tabular}}
\end{minipage}\hfill
\begin{minipage}[c]{0.48\linewidth}
\centering
\resizebox{\linewidth}{!}{
\begin{tabular}{l|ccccc}
\toprule
(b) $k$ (\%) & 0 & 80 & 90 & 95 & 100 \\
\midrule
PSNR$\uparrow$ & 13.70 & 16.45 & \textbf{16.68} & 16.51 & 9.93 \\
\bottomrule
\end{tabular}}
\end{minipage}
\end{table}

\subsection{Inference Efficiency Analysis}
\label{sec:efficiency}
We profile the inference cost of GAMMA on a single NVIDIA A800 GPU with input frames at $378 \times 518$ resolution and clips of $T=48$ frames. The complete 4D Gaussian reconstruction is obtained in a single forward pass within approximately 3.5 seconds, bypassing the hours of per-scene optimization required by methods such as Shape of Motion~\cite{som2024} and FreeTimeGS~\cite{wang2025freetimegs}. Once reconstructed, novel views at arbitrary timesteps can be rendered at 100+ FPS via standard Gaussian rasterization, as the temporal opacity modulation and linear motion model introduce negligible overhead over static 3DGS rendering. As shown in Tab.~\ref{tab:efficiency}, GAMMA reduces the reconstruction time by several orders of magnitude compared to optimization-based approaches while maintaining competitive speed among feed-forward methods.

\begin{table}[ht!]
\centering
\caption{Inference efficiency comparison. Wall-clock time of one forward pass on a 48-frame clip at $378\times518$, averaged over 40 sequences, with all methods timed on the same A800 GPU.}
\label{tab:efficiency}
\setlength{\tabcolsep}{16pt}
\begin{tabular}{lcc}
\toprule
Method & Type & Recon. Time $\downarrow$ \\
\midrule
L4GM~\cite{ren2024l4gm} & FF & 93 s \\
4DGT~\cite{xu20254dgt} & FF & 5.5 s \\
\textbf{Ours} & FF & \textbf{3.5 s} \\
\bottomrule
\end{tabular}
\end{table}

\section{Limitations}
GAMMA is still limited by the linear-motion assumption of 4D Gaussian primitives. While our two-stage training improves robustness to motion discontinuities, modeling highly non-linear motion remains challenging. Each primitive moves linearly within its lifespan, so a complex trajectory is approximated piecewise by successive short-lived primitives, and its accuracy depends on how finely the motion is segmented in time. Second, the time complexity of global attention is quadratic in the number of tokens, which limits the clip length that can be processed in a single pass; the training context of $T=24$ frames is a throughput decision rather than an architectural bound. Third, GAMMA requires posed input, which limits its direct use on unposed in-the-wild video.

\end{document}